\documentclass[10pt,twocolumn,letterpaper]{article}

\usepackage[pagenumbers]{cvpr} % To force page numbers, e.g. for an arXiv version

\usepackage{diagbox}
\usepackage{svg}
\usepackage{comment}
\usepackage{dsfont}
\usepackage{epsfig}
\usepackage{calc}
\usepackage{amssymb}
\usepackage{amstext}
\usepackage{amsmath}
\usepackage{amsthm}
\usepackage{pslatex}
\usepackage{algorithm2e}
\usepackage[bottom]{footmisc}

\definecolor{cvprblue}{rgb}{0.21,0.49,0.74}
\usepackage[pagebackref,breaklinks,colorlinks,citecolor=cvprblue]{hyperref}

\title{Augmentation-Induced Invariances for Contrastive Boundary-Representation CAD Learning}
\author{Kai Schütte\\
Volkswagen AG\\
Universität Osnabrück\\
{\tt\small kai.schuette@volkswagen.de}
\and
Edgar Heinert\\
Universität Osnabrück\\
{\tt\small edgar.heinert@uni-osnabrueck.de}
\and
Matthias Rottmann\\
Universität Osnabrück\\
{\tt\small matthias.rottmann@uni-osnabrueck.de}
}

\author{
    Kai Schütte$^{1,2}$ \quad Edgar Heinert$^{2}$ \quad Matthias Rottmann$^{2}$ \\
    {\normalsize $^1$Volkswagen AG},  %, Berliner Ring 2, 38440 Wolfsburg
    {\normalsize $^2$Universität Osnabrück} \\ %, Neuer Graben 29, 49074 Osnabrück
    {\tt\small kai.schuette@volkswagen.de, \{edgar.heinert, matthias.rottmann\}@uni-osnabrueck.de}
}

\begin{document}
\maketitle
\begin{abstract}
Recent advances in CAD automation increasingly rely on machine learning, yet labelled data remains limited in specialised engineering domains. Self-supervised contrastive learning offers a promising alternative, but the role of augmentation-induced invariances for boundary representation (B-Rep) models remains insufficiently understood. We address this gap through four main contributions. First, we present the first systematic study of augmentation design for SimCLR-style contrastive learning on B-Rep CAD models, evaluating geometric and topology-aware augmentations individually and in combination across classification and segmentation tasks. Second, we conduct a comprehensive evaluation using $k$-nearest neighbour analysis, few-shot learning, and fine-tuning across synthetic, user-generated, and engineering-oriented CAD datasets. Third, we investigate the cross-domain generalisation of learned representations using the most effective augmentation strategies. Finally, we show that augmentation effectiveness is strongly task dependent. Topology-altering augmentations provide the largest gains for graph-level classification, whereas node-level segmentation benefits primarily from geometric augmentations. Contrastive pretraining substantially improves sample efficiency and enables effective transfer across CAD domains. Particularly on engineering-oriented datasets, representations pretrained on synthetic and user-generated data provide substantial benefits, demonstrating that unlabelled data from other CAD domains can reduce the dependence on labelled engineering data.
\end{abstract} 
\section{\uppercase{Introduction}}
\label{sec:intro}

\begin{figure*}[htbp] 
    \centering 
    \includegraphics[width=\linewidth]{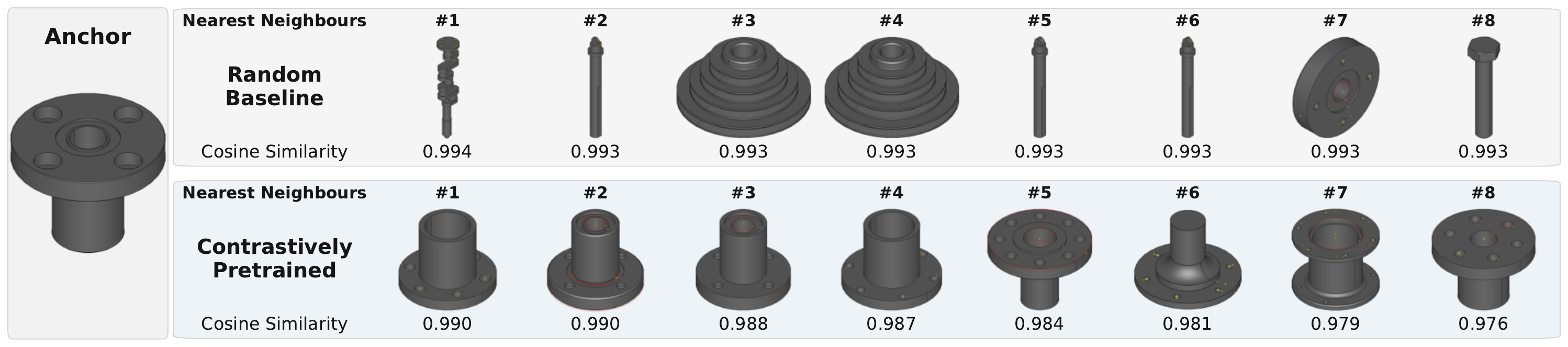} 
    \caption{Qualitative example of CAD model retrieval comparing an untrained UV-Net baseline and a contrastively pretrained model based on cosine similarity between model embeddings.}
    \label{fig:qualitative_example}
\end{figure*}

% Overall explanation
Computer-aided design (CAD) data is fundamental to modern engineering and manufacturing workflows, supporting applications such as geometric modelling, simulation, design verification, and production planning \cite{Lai2019,Lai2020,moriya2023graph,regassahundeFutureProspectsComputeraided2022,mounirCADModelSimplification2012}.
The increasing availability of CAD data has driven growing interest in using machine learning for tasks such as part retrieval, shape classification, and segmentation. Figure~\ref{fig:qualitative_example} illustrates such a retrieval setting, comparing model similarities obtained from an untrained and a contrastively pretrained UV-Net \cite{uv_net}.
%

%
% Data explanation
Despite this progress, learning-based methods are still limited by strong heterogeneity in data sources, annotation quality, and task definitions.
Existing CAD datasets differ substantially in modelling characteristics, annotation strategies, and intended applications. They span synthetic benchmarks \cite{ZHANG2024102318,uv_net,caoGraphRepresentation3D2020,hierarchicalcadnet2022}, user-generated repositories \cite{lambourne2021brepnet,Koch_2019_CVPR}, and engineering data \cite{ZOU2025103940,LUPINETTI2019103111}.
Obtaining high-quality annotations, particularly for engineering CAD models, is costly and time-consuming. These factors motivate the development of methods that leverage large collections of unlabelled CAD data while generalising across diverse CAD domains.
%
% Self-Supervised Learning
Self-supervised representation learning has therefore emerged as a promising direction for CAD analysis \cite{Quan2024Self-supervised,jonesSelfSupervisedRepresentationLearning2022,jung2024contrastcadcontrastivelearningbasedrepresentation,louBRepBERTPretrainingBoundary2023,liangCADCLReconstructParametric2025}. 
% Contrastive Learning
Among these approaches, contrastive learning has demonstrated strong performance by learning representations that are invariant to transformations of the same instance, yet remain discriminative across different instances \cite{chenSimpleFrameworkContrastive2020,huComprehensiveSurveyContrastive2024}. This is well suited to CAD data, where representations should capture meaningful geometric and topological structures while remaining robust to irrelevant variations.
% Data Augmentation
Data augmentation determines the invariances learned during contrastive pretraining and has a strong influence on downstream performance \cite{chenSimpleFrameworkContrastive2020,ericssonWhySelfSupervisedModels2021}. While recent methods successfully apply contrastive learning to CAD data \cite{Quan2024Self-supervised,cadgcl,louBRepBERTPretrainingBoundary2023,liangCADCLReconstructParametric2025,jung2024contrastcadcontrastivelearningbasedrepresentation}, augmentations are typically only evaluated within individual frameworks and on few datasets and downstream tasks. Consequently, it remains unclear how augmentation-induced invariances affect representation transfer across CAD domains, supervision regimes, and downstream tasks \cite{heidariGeometricDeepLearning2024}.
%
%The effect of contrastive pretraining on the learned representation space is illustrated qualitatively through CAD model retrieval in Figure~\ref{fig:qualitative_example}.
%
To address this gap, we present a systematic study of augmentation-induced invariances for SimCLR-style \cite{chenSimpleFrameworkContrastive2020}  contrastive learning on B-Rep CAD models using a fixed UV-Net \cite{uv_net} backbone. We investigate geometric and topology-aware augmentations, individually and in combination, using $k$-nearest neighbour evaluation, few-shot learning, and fine-tuning across synthetic, user-generated, and engineering-oriented CAD datasets. Based on the most effective augmentation strategies, we further investigate whether the learned representations generalise across these distinct CAD domains.
The contributions of this work can be summarised as follows:
\begin{enumerate}
\item We present the first systematic study of augmentation-induced invariances for SimCLR-style contrastive learning on B-Rep CAD models using a fixed UV-Net backbone, enabling a controlled comparison of augmentation strategies in isolation and combination.

\item We systematically evaluate topology-preserving, geometry-altering, and topology-altering augmentations, introduce the novel Split Face augmentation together with additional augmentations tailored to UV-Net representations, and analyse their effects across diverse CAD datasets and supervision regimes.

\item We investigate the generalisation of learned representations across domains by pretraining with the most effective augmentation strategies on synthetic, user-generated, and engineering-oriented CAD data and evaluating their transfer to other CAD domains. The results demonstrate effective cross-domain transfer, particularly to engineering-oriented datasets, showing that unlabelled data from other CAD domains can help reduce the dependence on labelled engineering data.

\item We demonstrate that augmentation effectiveness is strongly task dependent. Topology-altering augmentations deliver the largest improvements in graph-level classification, whereas geometric augmentations are most effective for node-level segmentation. Contrastive pretraining substantially improves sample efficiency across both tasks, with pretrained models often matching or exceeding the performance of randomly initialised models trained with two to ten times more labelled data.
\end{enumerate}
\section{\uppercase{Related Work}}
We review related work on CAD representations, datasets, self-supervised representation learning, and data augmentation.

\subsection{Input Representations and Learning Architectures}
Learning-based CAD analysis depends heavily on the underlying geometry and topology representations. Existing approaches employ voxel grids \cite{ZHANG201812,GHADAI2018263}, multi-view images \cite{Manda2021A}, point clouds \cite{multicad}, meshes \cite{hanockaMeshCNNNetworkEdge2019}, and STEP-entity graphs \cite{Mandelli2022CAD,milesApproachingSTEPFile2023}. While voxel-, image-, point-, and mesh-based methods generally sacrifice native CAD structure, STEP-entity-based approaches operate directly on CAD construction data, primarily capturing hierarchical design information rather than continuous surface geometry.
Most modern CAD-specific methods operate on face adjacency graphs instead, where nodes represent faces and edges encode adjacency relationships \cite{10.1145/325165.325218,Ansaldi1985An}. Recent B-rep architectures, including UV-Net \cite{uv_net}, BRepNet \cite{lambourne2021brepnet}, BRepMFR \cite{ZHANG2024102318}, AAGNet \cite{WU2024102661}, BRepFormer \cite{brepformer}, and BRT \cite{ZOU2025103940}, combine topology-aware message passing or attention over B-rep graphs with rich geometric embeddings. These include UV-grid based descriptors, continuous surface parameterisations, and learned attribute or token representations, achieving strong performance across a range of CAD analysis tasks. Accordingly, we adopt UV-Net as a representative B-rep architecture for our study.
\subsection{CAD Datasets and Domain Characteristics}
CAD benchmarks span synthetic \cite{ZHANG2024102318,hierarchicalcadnet2022,xiaMachiningFeatureTopological2024,fuBoundaryRepresentationCompatible2023,uv_net}, user-generated \cite{lambourne2021brepnet,Koch_2019_CVPR,angrishFabSearch3DCAD2019}, and engineering-oriented \cite{ZOU2025103940,LUPINETTI2019103111} datasets that differ in modelling complexity, annotation quality, and intended applications. Synthetic and user-generated datasets are typically larger and support scalable benchmarking. Engineering datasets such as TMCAD  \cite{ZOU2025103940} and 3DAssemblyRepository \cite{LUPINETTI2019103111} better reflect the geometric and topological complexity of practical CAD applications.
While HDD \cite{hdd}, derived from the 3DAssemblyRepository, provides manually curated segmentation labels, most other benchmarks generate annotations automatically from CAD construction operations \cite{lambourne2021brepnet,fuBoundaryRepresentationCompatible2023,xiaMachiningFeatureTopological2024,hierarchicalcadnet2022,ZHANG2024102318}. These differences in domain and annotation methodology motivate representation learning methods that generalise across heterogeneous CAD data sources while reducing dependence on task-specific labels.
\subsection{Representation Learning for CAD}

Most CAD learning methods rely on supervised learning and large quantities of labelled data \cite{uv_net,lambourne2021brepnet}, limiting their applicability across datasets with varying domains and annotation quality. Recent work has explored self-supervised representation learning, primarily through reconstruction-based and contrastive objectives. Reconstruction-based methods learn geometric structure through auxiliary tasks such as surface reconstruction or masked modelling \cite{jonesSelfSupervisedRepresentationLearning2022,ZOU2025103940}, whereas contrastive approaches align augmented views of CAD models and have been applied to graph-, B-rep-, and CAD-construction-based representations \cite{Quan2024Self-supervised,cadgcl,louBRepBERTPretrainingBoundary2023,liangCADCLReconstructParametric2025,jung2024contrastcadcontrastivelearningbasedrepresentation}.
Cross-dataset transfer has been investigated by BRepMFR \cite{ZHANG2024102318} and BRep-BERT \cite{louBRepBERTPretrainingBoundary2023}. However, these evaluations cover a limited range of CAD domains and do not systematically examine the role of augmentation-induced invariances in cross-domain transfer.
Furthermore, existing evaluations only consider a limited set of augmentations, datasets, or downstream tasks. 
To address this gap, we systematically investigate augmentation design within a fixed SimCLR-style framework with a UV-Net backbone. We employ $k$-nearest neighbour evaluation, few-shot learning, and fine-tuning across synthetic, hobbyist, and engineering-oriented CAD datasets. We further evaluate the cross-domain transfer of learned representations using the most effective augmentation strategies.

\subsection{Data Augmentations}
Data augmentation defines the invariances learned during contrastive training and therefore strongly influences downstream performance \cite{chenSimpleFrameworkContrastive2020,ericssonWhySelfSupervisedModels2021}. 
Existing augmentation strategies can be broadly grouped into topology-altering and geometry-based transformations. Topology-altering methods include node and edge removal \cite{Quan2024Self-supervised,liangCADCLReconstructParametric2025,cadgcl,uv_net}, connected subgraph sampling \cite{uv_net}, and subgraph replacement \cite{louBRepBERTPretrainingBoundary2023}. Geometry-based methods include rigid transformations such as rotation and scaling \cite{Gezawa2020A} as well as representation-specific perturbations for voxel- and point-based CAD representations \cite{chen3DShapeAugmentation2024}.
Despite this diversity, existing work typically evaluates only a small number of augmentations within individual learning frameworks or application settings. Consequently, it remains unclear which augmentation-induced invariances generalise across CAD domains, supervision regimes, and downstream tasks.
\section{\uppercase{Methodology}}
We investigate how augmentation-induced invariances influence the transferability of CAD representations using SimCLR-style \cite{chenSimpleFrameworkContrastive2020} contrastive learning with UV-Net \cite{uv_net} backbones. Separate models are trained for graph-level classification and node-level segmentation. To isolate the effect of individual augmentations, one contrastive model is trained per augmentation strategy.
The best-performing augmentations are subsequently evaluated in pairwise combinations, considering both application orders where order may affect the resulting transformation.
Learned representations are assessed using $k$-nearest neighbour evaluation, few-shot learning, and fine-tuning.
Finally, the most effective augmentation strategies are used to evaluate the transferability of learned representations across CAD domains.

\subsection{Contrastive Learning Setup}\label{sec:contrastive}
We adopt a SimCLR-style contrastive learning framework for self-supervised pretraining of UV-Net encoders \cite{chenSimpleFrameworkContrastive2020}. The objective is to learn CAD representations that are invariant to transformations introduced by data augmentations while preserving task-relevant geometric and topological information. To exploit multiple positive views of each CAD model, we employ the supervised contrastive objective \cite{khoslaSupervisedContrastiveLearning2020}, which generalises the InfoNCE objective to multiple positives.
%We adopt a SimCLR-style contrastive learning framework for self-supervised pretraining of UV-Net encoders \cite{chenSimpleFrameworkContrastive2020}. The objective is to learn CAD representations that are invariant to transformations introduced by data augmentations while preserving task-relevant geometric and topological information.
%
Given a batch of CAD models represented as B-Rep graphs,
\(\mathcal{B}=\{g_1,\dots,g_N\}\), each graph \(g_i\) and \(n_{\mathrm{augs}}\) independently augmented views are processed by the encoder \(f\) and projection head \(\phi\), producing \(n_{\mathrm{augs}}+1\) contrastive embeddings
\begin{equation}
z_i^{(m)}
=
\phi\!\left(f\!\left(\tilde{g}_i^{(m)}\right)\right),
\qquad
m=0,\dots,n_{\mathrm{augs}}.
\end{equation}
Embeddings originating from the same CAD model are treated as positives, while all remaining embeddings in the batch serve as negatives. The contrastive objective encourages different views of the same CAD model to have similar representations, thereby inducing the invariances defined by the applied augmentation strategy.
%
%Given a batch of CAD models represented as B-Rep graphs,
%\(\mathcal{B}=\{g_1,\dots,g_N\}\), two independently augmented
%views \(\tilde{g}_i\) and \(\hat{g}_i\) are generated for each graph \(g_i\). Each view is
%processed by the encoder \(f\) and a projection head \(\phi\), producing
%contrastive embeddings
%\[
%\tilde{z}_i=\phi(f(\tilde{g}_i)), \qquad
%\hat{z}_i=\phi(f(\hat{g}_i)).
%\]
%
%Positive pairs are formed from two augmented views of the same CAD model, while all remaining embeddings in the batch serve as negatives. The contrastive objective encourages different augmented views of the same CAD model to have similar representations, thereby inducing the invariances defined by the applied augmentation strategy.
%
Let \(M=(n_{\mathrm{augs}}+1)N\) denote the total number of embeddings in the batch, and let \(P(i)\) denote the set of positive embeddings corresponding to anchor embedding \(z_i\). For an anchor embedding \(z_i\), the loss is
\begin{equation}
\mathcal{L}_i
=
-
\frac{1}{|P(i)|}
\sum_{j\in P(i)}
\log
\frac{
\exp(\mathrm{sim}(z_i,z_j)/\tau)
}{
\sum_{k=1}^{M}
\mathds{1}_{[k\neq i]}
\exp(\mathrm{sim}(z_i,z_k)/\tau)
},
\end{equation}
%Collecting all \(2N\) augmented embeddings into
%\[
%\{z_1,\dots,z_{2N}\}
%=
%\{\tilde{z}_1,\hat{z}_1,\dots,\tilde{z}_N,\hat{z}_N\},
%\]
%where \(p(i)\) denotes the positive counterpart of embedding \(z_i\). We adopt the standard SimCLR contrastive objective. For an anchor embedding \(z_i\), the
%loss is
%\[
%\ell_i =
%-\log
%\frac{
%\exp(\mathrm{sim}(z_i,z_{p(i)})/\tau)
%}{
%\sum_{k=1}^{2N}
%\mathds{1}_{[k\neq i]}
%\exp(\mathrm{sim}(z_i,z_k)/\tau)
%},
%\]
where \(\tau=0.1\) is the temperature parameter. Similarity is computed using cosine similarity
\begin{equation}
\mathrm{sim}(z_i,z_j)
=
\frac{z_i^\top z_j}{\|z_i\|_2\|z_j\|_2}.
\end{equation}
The final contrastive loss is averaged over all \(M\) embeddings,
%The final contrastive loss is averaged over all \(2N\) augmented views,
\begin{equation}
\mathcal{L}
=
\frac{1}{M}
\sum_{i=1}^{M}
\mathcal{L}_i.
\end{equation}
%\[
%\mathcal{L}
%=
%\frac{1}{2N}
%\sum_{i=1}^{2N}
%\ell_i.
%\]
After pretraining, the projection head \(\phi\) is discarded and only the pretrained encoder \(f\) is retained for downstream tasks.
Contrastive pretraining is performed for 100 epochs using a batch size of 100 and 2 augmented views. For domain-generalisation pretraining on engineering data, the batch size is reduced to 20 due to the substantially larger graphs and associated memory requirements (Figure~\ref{fig:avg_faces}). All remaining optimisation hyperparameters follow the original UV-Net implementation.
As a baseline, we evaluate randomly initialised UV-Net encoders trained directly on the downstream tasks without contrastive pretraining (Random Baseline). Using identical downstream training protocols isolates the effect of contrastive pretraining.
\subsection{Augmentations}\label{sec:augmentations}
Data augmentation determines the invariances learned during contrastive pretraining. For CAD models, augmentations should introduce sufficient variation while preserving the geometric and topological information required for downstream tasks. We therefore design augmentations targeting complementary aspects of the UV-Net representation, namely geometry, topology, and parameterisation.
The augmentations are grouped into geometry-preserving, geometry-altering, and topology-altering transformations. Besides established augmentations, we introduce Face Splitting together with UV-Grid Rotation, UV-Grid Mirroring, Edge Mirroring, Face Noise, and Edge Noise, which operate directly on UV-Net representations.
\subsubsection{Geometry Preserving}
These augmentations preserve the underlying CAD geometry while modifying its representation, parameterisation, or topological decomposition. They therefore encourage invariance to alternative but equivalent representations of the same part.
\begin{itemize}
    \item \textbf{Rotate} applies a random rigid rotation to the entire CAD model. All geometric features are transformed consistently.
    \item \textbf{Mirror Edge} reverses the order of sampled edge coordinates. % 30% of edges mirrored
    \item \textbf{Mirror Grid} mirrors UV grids along one axis. % 30\% of uv-grids mirrored
    \item \textbf{Rotate Grid} rotates UV grids by multiples of $90^\circ$.% 30\% of UV-Grids rotated
\end{itemize}
\subsubsection{Geometry Altering}
These augmentations perturb the geometric description of a CAD model while preserving its graph structure. They encourage robustness to small geometric variations without changing topological relationships.
\begin{itemize}
\item \textbf{Edge Noise} perturbs edge instance coordinates by adding uniformly distributed noise within a fixed range.
% novel in a way, I think for different data representations there may have been a paper, but not for FAGs
\item \textbf{Face Noise} applies analogous perturbations to the UV-grid coordinates of faces.% novel in a way, I think for different data representations there may have been a paper, but not for FAGs
\end{itemize}
\subsubsection{Topology Altering}
These augmentations modify graph connectivity or the observable topological structure without directly perturbing the geometric attributes associated with individual faces. They encourage representations that remain robust to structural changes in the face adjacency graph.
\begin{itemize}
    \item \textbf{Drop Nodes} removes a randomly selected subset of nodes (faces) from the graph. % 40\% of Nodes dropped
    \item \textbf{Drop Edges} randomly removes adjacency edges between faces. % 40\% of Edges dropped
    \item \textbf{2-Hop Subgraph Sampling} constructs a local subgraph by retaining only nodes within a fixed graph distance from a randomly selected node.
    \item \textbf{Split Face} divides selected faces along their UV domain into two sub-faces. The resulting UV grids are interpolated to the original resolution and graph connectivity is updated accordingly, creating alternative graph decompositions of the same geometry. % 40\% of faces split
\end{itemize}
All augmentations are applied online during contrastive pretraining.  Rotation angles are sampled uniformly over $360^\circ$. Node and edge dropping remove 40\% of the corresponding graph elements, while Split Face splits 40\% of faces. All remaining augmentations are applied independently with probability 0.3, while Face and Edge Noise add uniformly distributed perturbations in (-0.2,0.2).
\subsection{UV-Net Backbone}\label{sec:architecture}
We use separate UV-Net \cite{uv_net} encoders for graph-level classification and node-level segmentation. During contrastive pretraining, the task-specific prediction heads are replaced by a projection head, which is discarded after pretraining. For downstream evaluation, the standard nonlinear UV-Net classifier is restored and operates on graph-level embeddings for classification and node-level embeddings for segmentation.
\section{EXPERIMENTAL SETUP}
The following sections describe the datasets, data splits, training protocols, and evaluation procedures used throughout the study.
\subsection{Datasets}\label{sec:datasets}
\begin{figure}[t]
  \centering
  \includegraphics[width=\columnwidth]{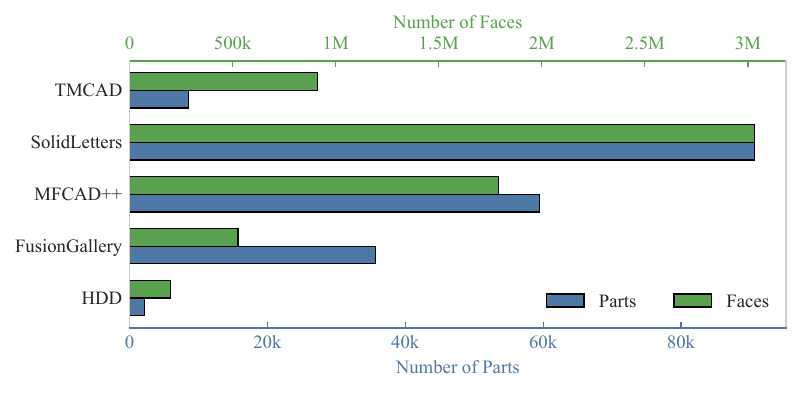}
  \caption{Number of CAD models and total B-Rep faces per dataset, illustrating differences in dataset size.}
  \label{fig:dataset_stats}
\end{figure}

\begin{figure}[t]
  \centering
  \includegraphics[width=\columnwidth]{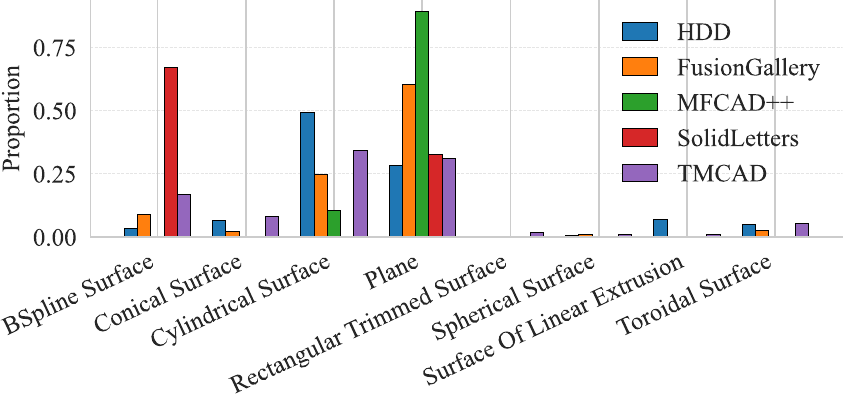}
    \caption{Distribution of face types across the evaluated CAD datasets, illustrating differences in the geometric characteristics of synthetic, hobbyist, and engineering-oriented data.}
  \label{fig:face_dist}
\end{figure}

\begin{figure}[t]
  \centering
  \includegraphics[width=\columnwidth]{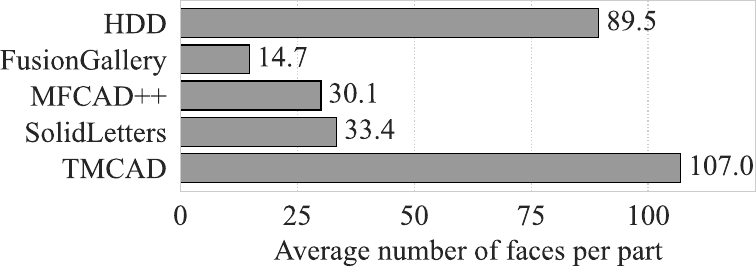}
  \caption{Average number of B-Rep faces per part across the evaluated CAD datasets, reflecting differences in geometric complexity.}
  \label{fig:avg_faces}
\end{figure}

The evaluation covers synthetic, hobbyist, and engineering-oriented CAD datasets for both classification and segmentation. For classification, \textit{TMCAD} \cite{ZOU2025103940} comprises 10 classes and combines engineering-oriented and hobbyist CAD models with diverse geometric structures. \textit{SolidLetters} \cite{uv_net} provides a synthetic benchmark with 26 classes. For segmentation, \textit{MFCAD++} \cite{hierarchicalcadnet2022} represents synthetic CAD data with 24 classes, \textit{FusionGallery} \cite{lambourne2021brepnet} captures hobbyist models across 8 classes, and \textit{HDD} \cite{hdd} contains engineering CAD models with 2 segmentation classes.
The datasets differ substantially in both size and geometric characteristics. Figure~\ref{fig:dataset_stats} compares the number of parts and B-rep faces available in each dataset, while Figures~\ref{fig:face_dist} and~\ref{fig:avg_faces} illustrate differences in face-type distributions and average model complexity.
The synthetic datasets, \textit{SolidLetters} and \textit{MFCAD++}, are dominated by B-spline surfaces and planar faces, respectively, whereas the user-generated hobbyist \textit{FusionGallery} exhibits greater geometric diversity. The engineering-oriented datasets, \textit{TMCAD} and \textit{HDD}, contain the broadest distribution of surface types, suggesting that they better reflect the geometric complexity encountered in practical CAD applications.
% new
As seen in Figure \ref{fig:avg_faces}, engineering-oriented datasets contain substantially more faces per part than synthetic and hobbyist datasets, indicating more complex geometric and topological structures. %
\subsection{Sampling Strategy}\label{sec:sampling}

Each dataset is partitioned into 60\% training, 20\% validation, and 20\% test data. For classification datasets, stratified sampling is used to preserve class distributions. For segmentation datasets, the Wasserstein-Distance Evolutionary Stratification method \cite{wdes} is adapted to balance both the number of faces per part and the distribution of faces per class, accounting for the substantial variation in geometric complexity across CAD models.
For contrastive pretraining, the training splits of all datasets are combined into a single unlabeled pretraining set, while the corresponding validation splits are used for checkpoint selection. For the domain-generalisation experiments, the same training and validation splits are used, but pretraining is restricted to datasets of the respective CAD domain. Labels are ignored during pretraining and test sets remain untouched until downstream evaluation.
Downstream experiments are performed independently on each dataset. Fine-tuning uses varying fractions of the training split, with validation data for model selection and the test split for evaluation. For \(k\)-nearest neighbour evaluation, embeddings from the full training split serve as the reference set.
Few-shot experiments sample a fixed number \(n\) of labelled training examples per class for classification, and \(n\) parts containing the target class for segmentation. Non-target classes are masked during segmentation training to reduce sampling bias. KNN and few-shot experiments are repeated three times with different random seeds, as are representative fine-tuning experiments. Reported results are averaged across runs, with run-to-run standard deviations reported or discussed where relevant. Additionally, contrastive pretraining was repeated three times for a representative augmentation configuration, showing no noteworthy variation in downstream performance.

\section{\uppercase{Numerical Results}}
We evaluate how augmentation-induced invariances influence the quality and transferability of contrastive CAD representations across CAD domains, downstream tasks, and supervision regimes. Specifically, the experiments address four questions: (1) Does contrastive pretraining improve downstream performance compared with training from random initialisation? (2) Which augmentation strategies induce the most useful invariances, individually and in combination? (3) How do these effects vary between graph-level classification and node-level segmentation and how do they change with the amount of labelled data? (4) To what extent do representations learned on one CAD domain transfer to others?

\subsection{Classification}\label{ssec:cls}
We evaluate graph-level representations using $k$-nearest neighbour classification, few-shot learning, and supervised fine-tuning. Across these evaluations, topology-altering augmentations generally provide the strongest improvements, while the benefit of combining augmentations depends on the target dataset and supervision regime.

\subsubsection{KNN-Tests}
\begin{figure}[htbp]
  \centering
  \includegraphics[width=\columnwidth]{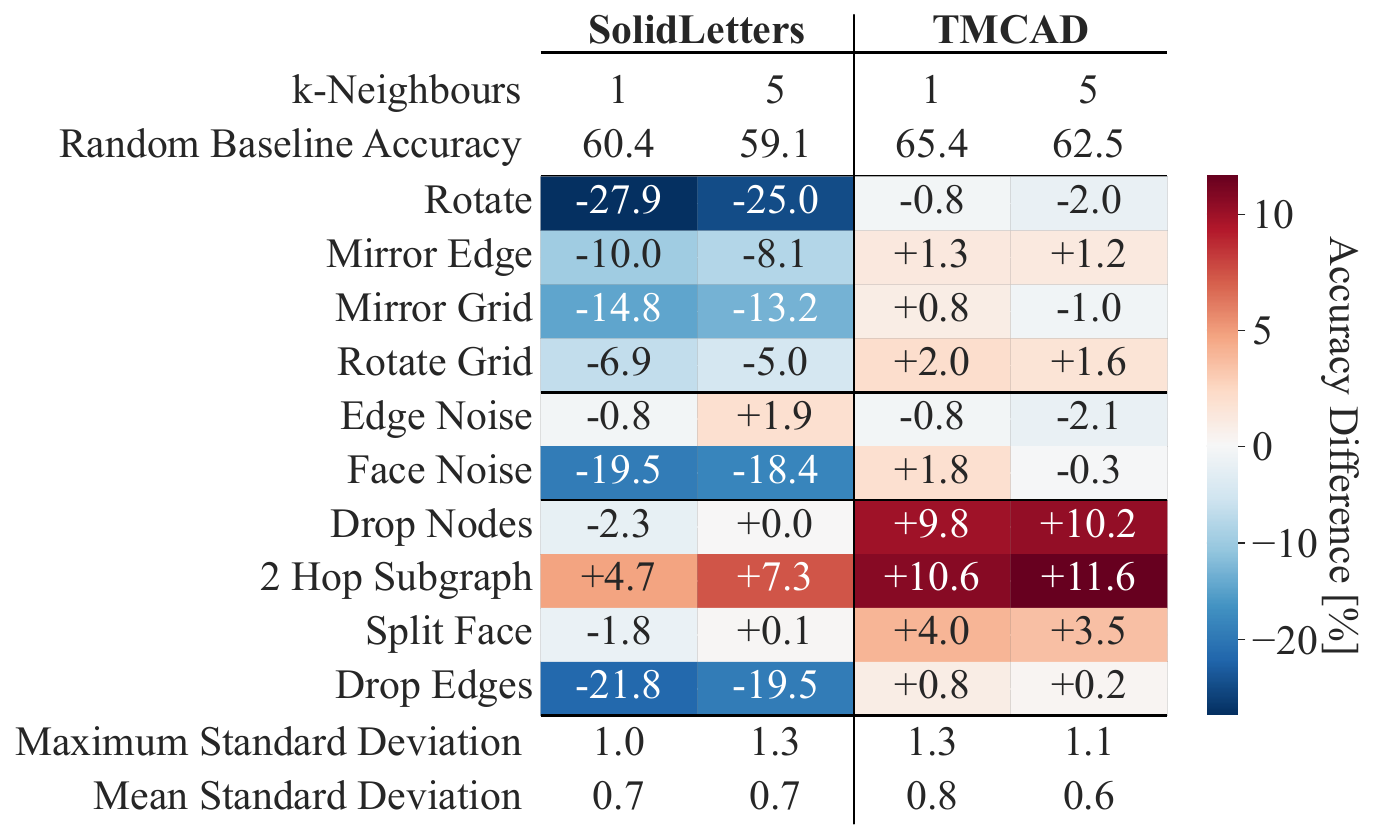}
    \caption{Difference in KNN accuracy from the randomly initialised baseline for individual contrastive pretraining augmentations. Separators indicate augmentation categories.}
  \label{fig:knn_one}
\end{figure}

\begin{figure}[htbp]
  \centering
  \includegraphics[width=\columnwidth]{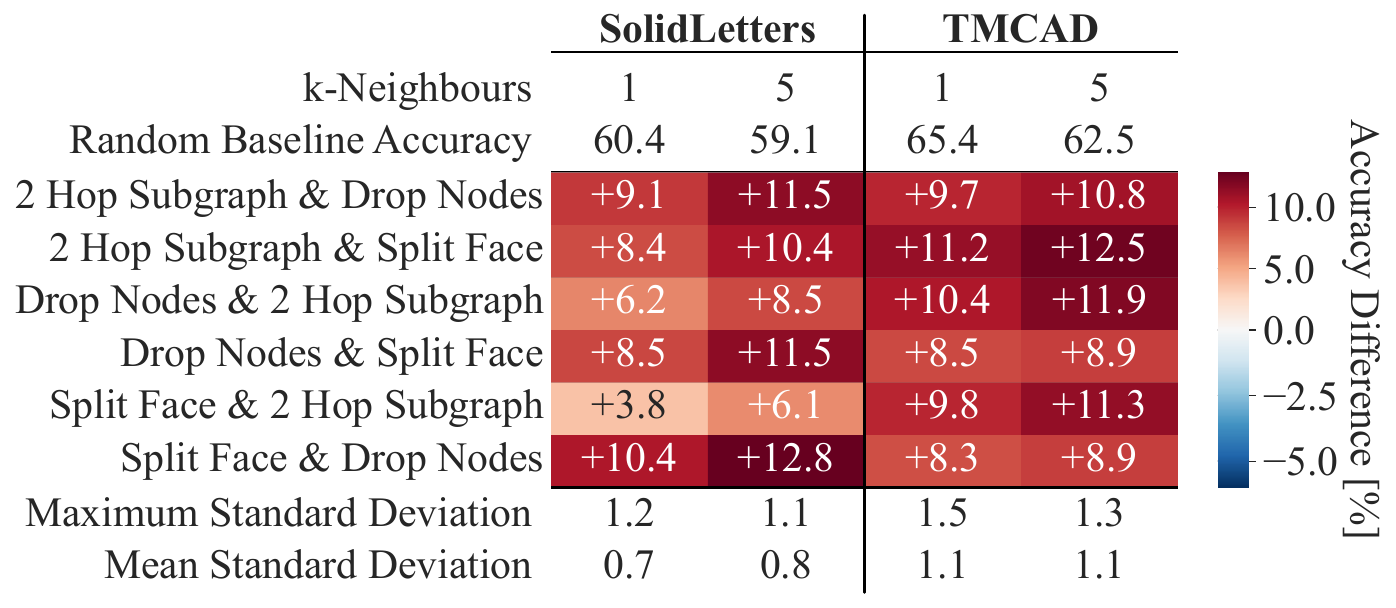}
    \caption{Difference in KNN accuracy from the randomly initialised baseline after contrastive pretraining with augmentation pairs.}  \label{fig:knn_multi}
\end{figure}

We first assess the quality of the learned representations without downstream training using $k$-nearest neighbour classifiers with $k=1$ and $k=5$. %This isolates the representations learned during contrastive pretraining from the effects of downstream optimisation.
Figure~\ref{fig:knn_one} shows that topology-altering augmentations generally produce the most effective representations for classification. Among these, 2-Hop Subgraph consistently achieves the strongest performance across both datasets. while Drop Nodes and Split Face also offer notable improvements on TMCAD. The exception among the topology-altering augmentations is Drop Edges, which provides no noticeable benefit to the baseline. Geometry-preserving and geometry-altering augmentations provide only limited improvements, if any. Overall, the results indicate that augmentations introducing meaningful structural variation, particularly those modifying the number of graph nodes, induce more useful invariances than purely geometric transformations or arbitrary removal of graph connectivity.
Combining augmentations, as shown in Figure~\ref{fig:knn_multi}, can further improve representation quality, although the effect differs across datasets. On TMCAD, augmentation pairs perform similarly to the strongest individual augmentation, suggesting little additional benefit from combining invariances. In contrast, SolidLetters benefits substantially from augmentation combinations, with the best pair improving accuracy by 12.8 \% over the baseline compared with 7.3 \% for the strongest individual augmentation. The results also indicate that the order in which augmentations are applied can affect representation quality.

\subsubsection{Few-Shot Classification}
\begin{figure}[htbp]
  \centering
  \includegraphics[width=\columnwidth]{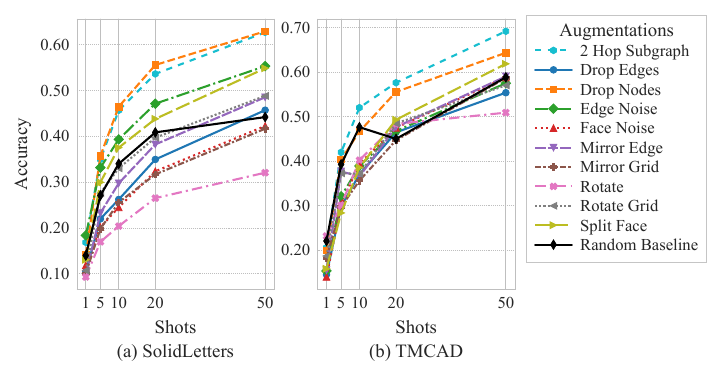}
  \caption{Few-shot classification accuracy after contrastive pretraining with individual augmentations.}
  \label{fig:fsc_single}
\end{figure}

\begin{figure}[htbp]
  \centering
  \includegraphics[width=\columnwidth]{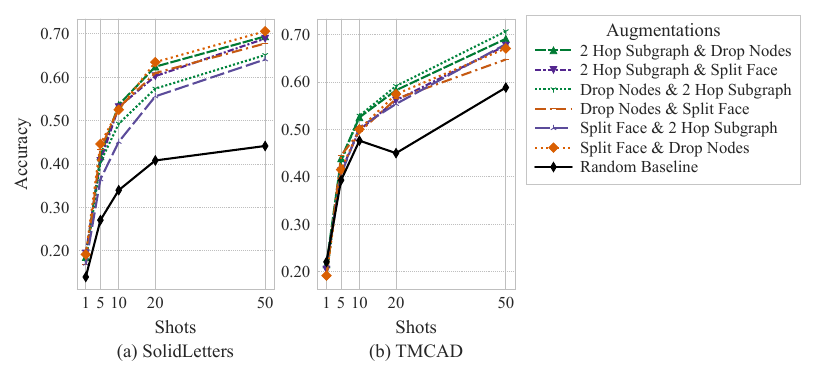}
  \caption{Few-shot classification accuracy after contrastive pretraining with augmentation pairs.}
  \label{fig:fsc_multi}
\end{figure}

We next investigate whether the representation-level improvements observed in the KNN evaluation translate into better performance when only a limited number of labelled training samples is available.
Figure~\ref{fig:fsc_single} shows that the overall ranking largely mirrors the KNN evaluation. Topology-altering augmentations that modify the number of graph nodes, namely 2-Hop Subgraph, Drop Nodes, and Split Face, again provide among the largest improvements across both datasets. Most other augmentations perform similarly to the random baseline or slightly worse, indicating that the benefits of contrastive pretraining depend strongly on the induced invariances rather than pretraining alone. Compared to the KNN evaluation, however, the advantages of the best-performing topology-altering augmentations become more pronounced on both datasets, demonstrating that they substantially improve sample efficiency when labelled data are scarce. Run-to-run variation remains small, with maximum standard deviations below 0.02 on SolidLetters and 0.03 on TMCAD.
Augmentation combinations yield further substantial improvements over the random baseline, as shown in Figure~\ref{fig:fsc_multi}, with the benefits becoming more consistent beyond the 1-shot setting. On SolidLetters all augmentation pairs, and on TMCAD, two augmentation pairs trained with only 20 labelled samples already substantially outperform the random baseline trained with 50 samples. Some differences between individual combinations on TMCAD fall within the observed maximum run-to-run variation. Maximum standard deviations remain below 0.02 on SolidLetters and below 0.03 on TMCAD. Overall, these results demonstrate that suitable augmentation combinations can substantially reduce labelled data requirements.
%
%
%
%\begin{tabular}{|p{3.6cm}|c|p{3.6cm}|c|c|}
%
\subsubsection{Fine-Tuning}
\begin{figure}[tbp]
  \centering
  \includegraphics[width=\columnwidth]{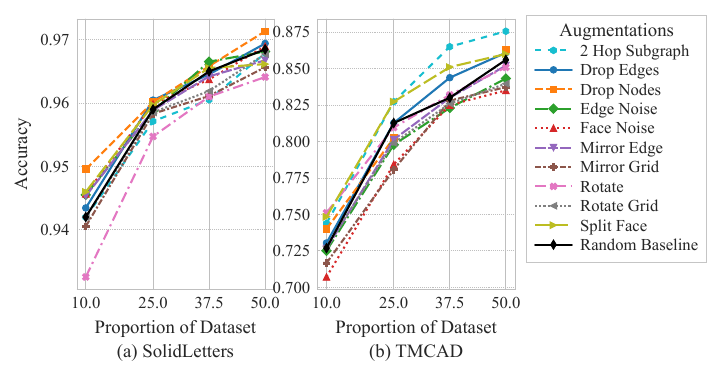}
  \caption{Classification accuracy after contrastive pretraining with individual augmentations and supervised fine-tuning using different fractions of the training data.}
  \label{fig:fine_tuning_cls_single}
\end{figure}

Finally, we investigate whether the observed improvements persist when increasing amounts of labelled training data become available through supervised fine-tuning.
Figure~\ref{fig:fine_tuning_cls_single} shows that the trends observed in the previous experiments largely persist during fine-tuning. On the synthetic SolidLetters benchmark, the randomly initialised baseline already exceeds 0.94 accuracy, leaving little room for improvement. Consequently, differences between the pretrained models and the baseline remain small. In contrast, the engineering-oriented TMCAD dataset continues to benefit substantially from contrastive pretraining. The topology-altering augmentations 2-Hop Subgraph, Drop Nodes, and Split Face again achieve strong performance. As more labelled data become available, these improvements generally diminish. Run-to-run variation is small on SolidLetters, with a mean standard deviation of 0.0022 and a maximum of 0.01, while TMCAD exhibits greater variability, with a mean of 0.01 and a maximum of 0.02, which may be partly due to TMCAD's smaller dataset size.
\begin{figure}[htbp]
  \centering
  \includegraphics[width=\columnwidth]{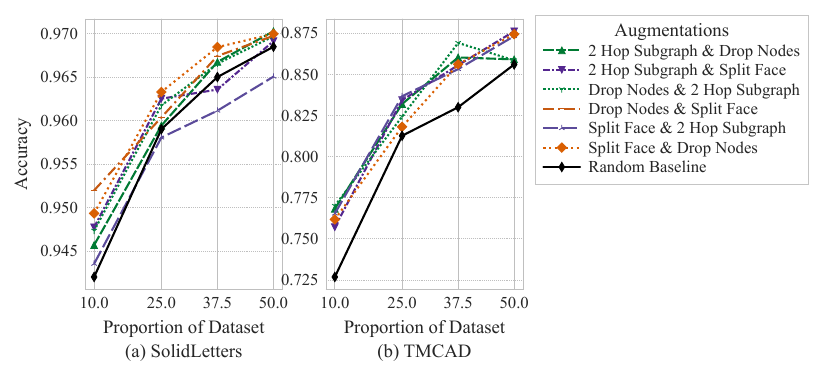}
    \caption{Classification accuracy after contrastive pretraining with augmentation pairs and supervised fine-tuning on different fractions of the training data.}
  \label{fig:fine_tuning_cls_multi}
\end{figure}
Figure~\ref{fig:fine_tuning_cls_multi} shows that combining augmentations further improves fine-tuning performance, particularly on TMCAD. On SolidLetters, improvements over the best single augmentation remain comparatively small, whereas nearly all combinations consistently outperform the baseline. In contrast, TMCAD benefits more noticeably from combined augmentations, particularly at lower training fractions. These improvements exceed the observed run-to-run variation, although differences between individual augmentation pairs are less pronounced. As more labelled data become available, these gains generally diminish and the performances converge. Notably, the strongest combined augmentation at 37.5\% of the TMCAD training data already outperforms the random baseline trained on 50\%, further demonstrating the improved sample efficiency provided by contrastive pretraining.
We next investigate whether these observations also hold for segmentation, where representations are learned at the node level rather than the graph level.
\subsection{Segmentation}
In contrast to classification, segmentation imposes different constraints on augmentation design. Augmentations that modify the number of graph nodes are excluded because they alter the correspondence between graph nodes and segmentation labels. Consequently, the following experiments focus on augmentations that preserve node correspondence while modifying geometric attributes or graph connectivity.

\subsubsection{Nodewise KNN Tests}
\begin{figure}[htbp]
  \centering
  \includegraphics[width=\columnwidth]{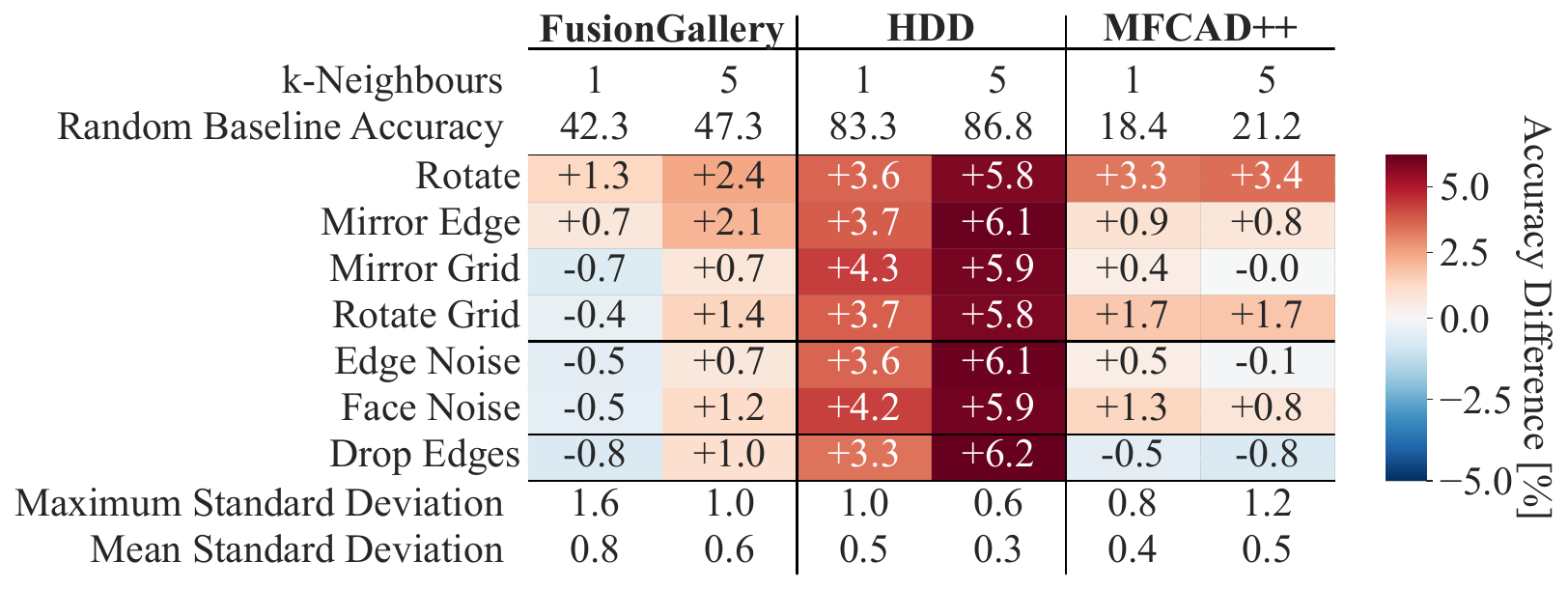}
    \caption{Difference in KNN accuracy from the randomly initialised baseline after contrastive pretraining with individual augmentations. Separators indicate augmentation categories.}
  \label{fig:knn_one_seg}
\end{figure}

\begin{figure}[htbp]
  \centering
  \includegraphics[width=\columnwidth]{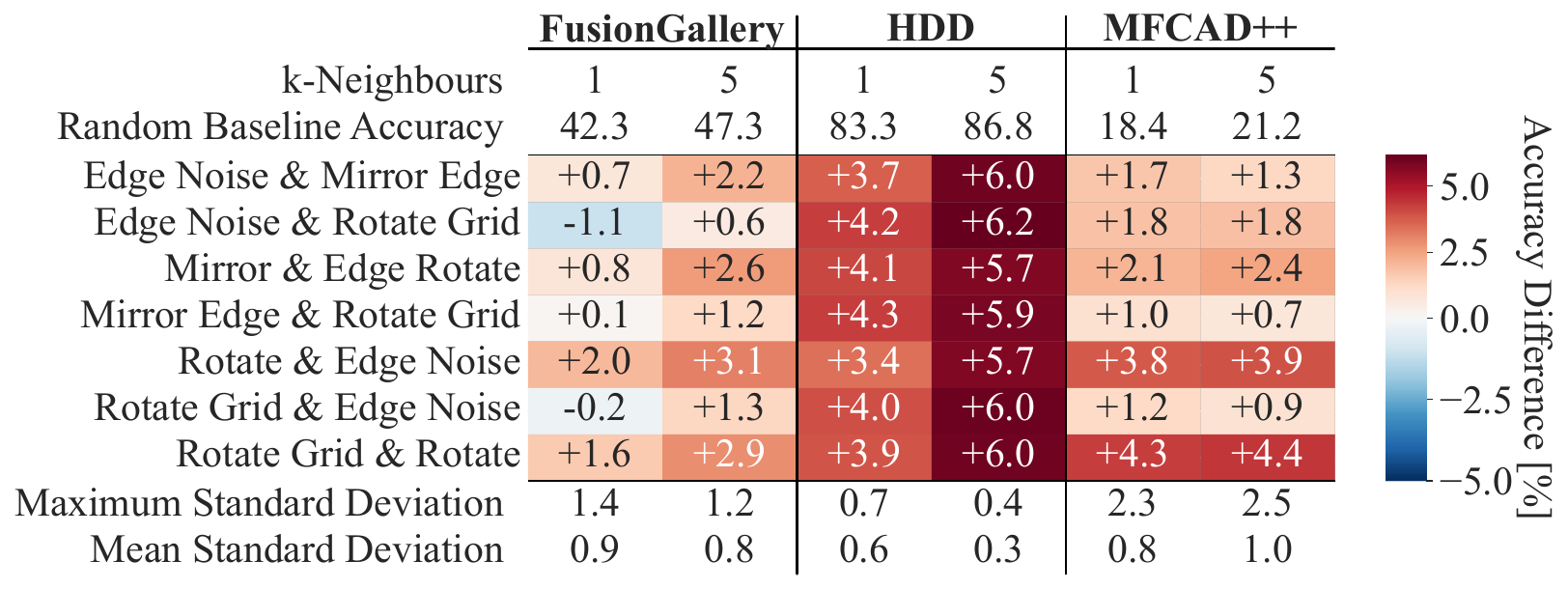}
    \caption{Difference in KNN accuracy from the randomly initialised baseline after contrastive pretraining with augmentation pairs.}
\label{fig:knn_multi_seg}
\end{figure}

We first evaluate the learned node representations using nodewise $k$-nearest neighbour classification without downstream training.
Figure~\ref{fig:knn_one_seg} reveals a markedly different trend from the classification experiments. Rotation and Mirror Edge consistently improve performance across all datasets and neighbourhood sizes, with Rotation generally achieving the stronger gains. The largest improvements are observed on the engineering-oriented HDD dataset, where all evaluated augmentations provide substantial gains over the random baseline. In contrast, the effects on FusionGallery and MFCAD++ are more augmentation-dependent. Overall, these findings indicate that geometry-preserving transformations induce particularly useful invariances for node-level representations, contrasting with the topology-altering augmentations favoured for graph-level classification.
Combining augmentations further improves the performance of the learned node-level representations on FusionGallery and MFCAD++. On HDD, the augmentation pairs maintain gains observed with single augmentations. The MFCAD++ and Fusiongallery benchmarks especially benefit from rotation-based augmentation pairs (see Figure~\ref{fig:knn_multi_seg}).
Overall, combining geometric augmentations can improve node-level representations further, although the gains are generally less consistent than those observed for graph-level classification.

\subsubsection{Few-shot Segmentation}\label{sec:fss}
\begin{figure}[htbp]
  \centering
  \includegraphics[width=\columnwidth]{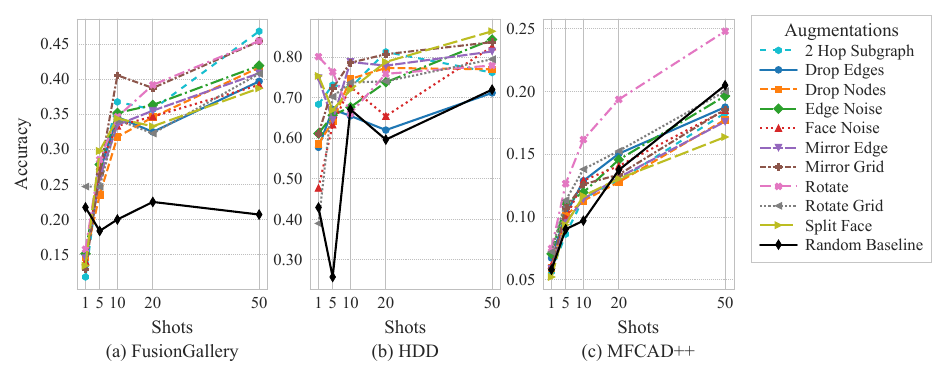}
  \caption{Few-shot segmentation accuracy after contrastive pretraining with individual augmentations. The encoder is frozen and only the classifier head is trained.}
  \label{fig:fss_single}
\end{figure}

\begin{figure}[htb]
  \centering
  \includegraphics[width=\columnwidth]{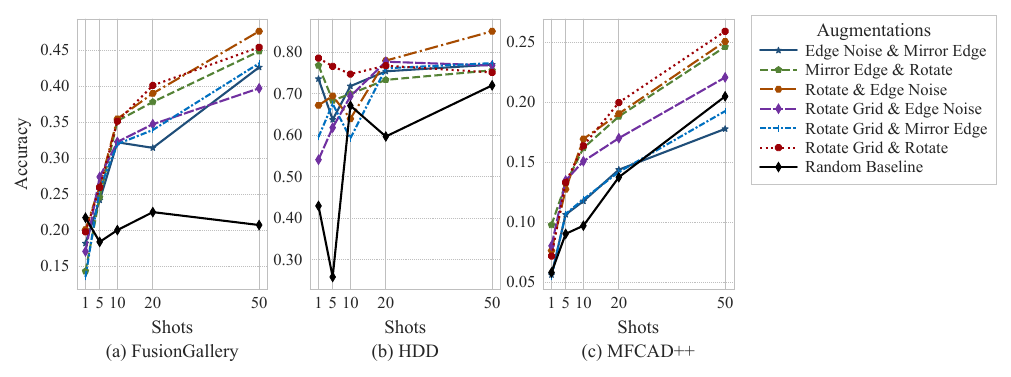}
  \caption{Few-shot segmentation accuracy after contrastive pretraining with augmentation pairs. The encoder is frozen and only the classifier head is trained.}
  \label{fig:fss_multi}
\end{figure}

We next investigate whether the representation-level improvements observed in the nodewise KNN evaluation translate into improved sample efficiency when only a limited number of labelled training parts is available.
Few-shot segmentation demonstrates substantial improvements in sample efficiency across all three datasets (Figure~\ref{fig:fss_single}). Nearly all evaluated augmentations outperform the random baseline once more than a few labelled training parts are available, with Rotate providing particularly strong performance.
Although absolute performance on MFCAD++ remains comparatively low, the pretrained models consistently improve upon the baseline. HDD exhibits considerably higher run-to-run variability in the 1-shot setting, with a maximum standard deviation of 0.145 compared with 0.023 on FusionGallery and 0.026 on MFCAD++. This likely reflects the segmentation sampling procedure, where individual sampled parts can provide substantially different numbers and compositions of labelled faces. The effect diminishes with additional supervision, with the maximum standard deviation on HDD falling to 0.03 at 10 shots. Notably, on FusionGallery and HDD, most pretrained models using only five labelled parts per class already outperform the random baseline trained with 50 parts. This represents a tenfold reduction in labelled parts while achieving higher segmentation accuracy, demonstrating a substantial improvement in sample efficiency.
Combining augmentations yields a modest additional improvement over the strongest individual augmentations across all three datasets (Figure~\ref{fig:fss_multi}). Rotation-based combinations perform particularly well on MFCAD++, and also achieve competitive performance on FusionGallery and HDD. The differences between augmentation pairs are less conclusive on HDD due to the comparatively high run-to-run variation, with maximum standard deviations ranging from 0.063 to 0.076 across 1 to 20 shots. Nevertheless, the substantial gains in sample efficiency are maintained. On FusionGallery and HDD, most augmentation pairs using only five labelled parts per class already outperform the random baseline trained with 50 parts.

\subsubsection{Fine-Tuning}
\begin{figure}[tb]
  \centering
  \includegraphics[width=\columnwidth]{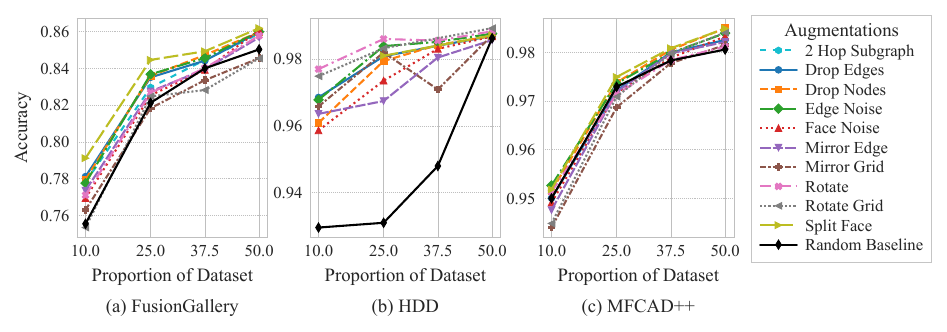}
    \caption{Segmentation accuracy after contrastive pretraining with individual augmentations and supervised fine-tuning on different fractions of the training data.}
  \label{fig:fine_tuning_single}
\end{figure}

\begin{figure}[t]
  \centering
  \includegraphics[width=\columnwidth]{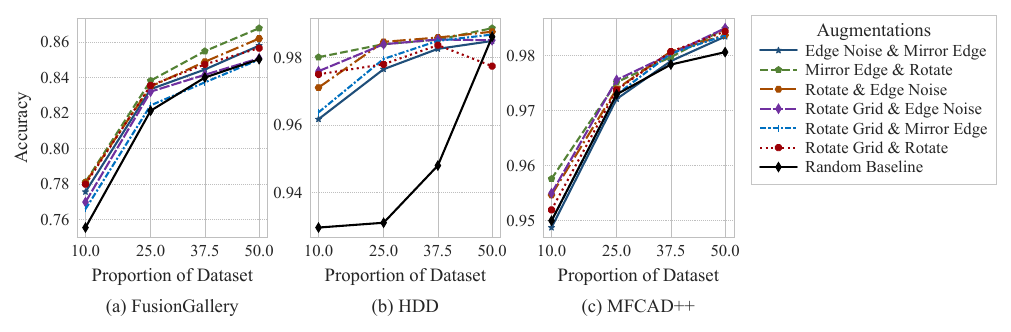}
  \caption{Segmentation accuracy after contrastive pretraining with augmentation pairs and supervised fine-tuning on different fractions of the training data.}
  \label{fig:fine_tuning_multi}
\end{figure}

As previously done for classification, we evaluate contrastive pre-training with increasing proportions of labelled training data during supervised fine-tuning.
The advantages of contrastive pretraining gradually decrease as more labelled data become available, with the magnitude varying across datasets as seen in Figure \ref{fig:fine_tuning_single}. On the engineering-oriented HDD dataset, all augmentations clearly outperform the random baseline up to 37.5\% of the training data, before converging at 50\%. Notably, several pretrained models using only 25\% of the training data already exceed the random baseline trained with 50\%, demonstrating substantially improved sample efficiency.
On FusionGallery, most augmentations consistently outperform the baseline across all training fractions, although the gains decrease with increasing available data. On MFCAD++, improvements are similarly consistent across training fractions, but remain comparatively small due to the already high baseline performance. Although run-to-run variation on MFCAD++ is particularly low, with a mean standard deviation of 0.001, some of the minor improvements observed at higher training fractions may fall within this range.
Figure~\ref{fig:fine_tuning_multi} shows that combining the selected augmentation pairs largely preserves the trends observed for individual augmentations. On FusionGallery and HDD, the most effective augmentation pairs perform similarly to the best single augmentations, indicating that choosing an appropriate geometric augmentation is more important than combining multiple transformations. On MFCAD++, augmentation pairs provide some additional benefit with 10\% of the training data, while at higher training fractions the difference to the best individual augmentation remains small. Overall, these results reinforce the conclusion that, unlike in graph-level classification, node-level segmentation primarily benefits from choosing suitable geometric augmentations, while the additional benefit of augmentation composition is limited.

\subsection{Domain Generalisation}
To investigate whether representations learned during contrastive pretraining generalise across CAD domains, we seperately pretrain models using datasets from the three different CAD domains introduced earlier, namely hobbyist (FusionGallery), engineering (TMCAD, HDD) and synthetic (MFCAD++, SolidLetters). Classification models use Split Face and Drop Nodes, while segmentation models use Mirror Edge and Rotate, based on their strong performance in the preceding experiments. The resulting representations are evaluated using the same KNN, few-shot, and fine-tuning protocols as before. The amount of available pretraining data differs considerably between domains (Figure~\ref{fig:dataset_stats}). Consequently, differences in transfer performance cannot be attributed to domain shift alone, as the size and geometric characteristics of the pretraining data may also influence the learned representations.
\subsubsection{Classification}
\begin{figure}[htb]
  \centering
  \includegraphics[width=\columnwidth]{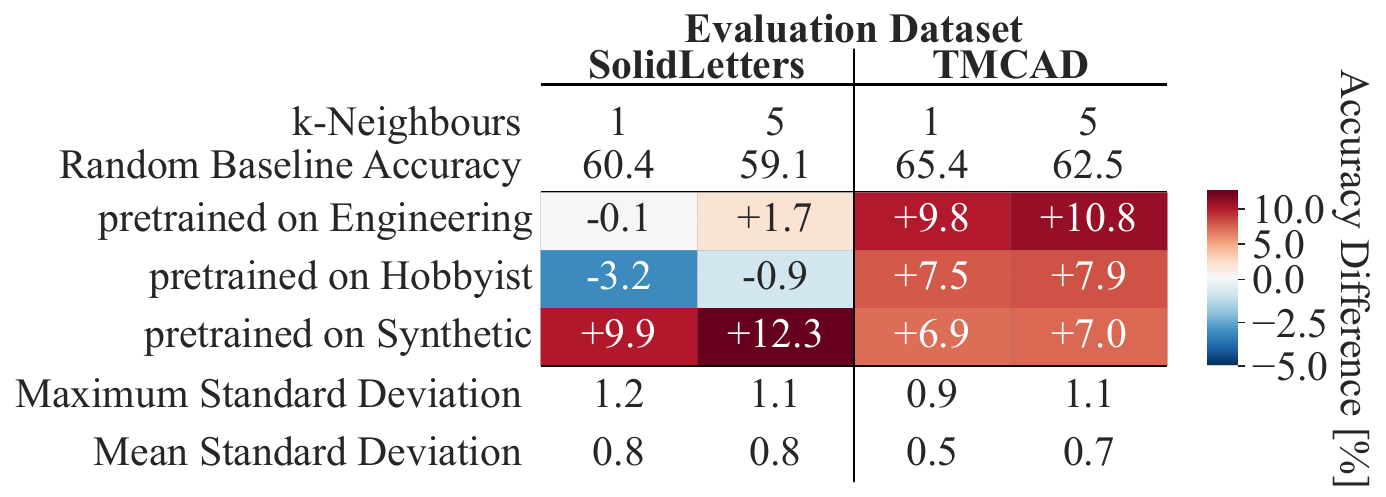}
    \caption{Difference in KNN accuracy from the randomly initialised baseline after contrastive pretraining on datasets from different CAD domains using Drop Nodes and Split Face.}
  \label{fig:knn_cls_domain}
\end{figure}

The KNN results demonstrate effective transfer to the engineering-oriented TMCAD dataset from all three pretraining domains (see Figure~\ref{fig:knn_cls_domain}). Engineering pretraining performs strongest, while hobbyist and synthetic pretraining still provide improvements of around 7 percentage points. Notably, this shows that representations learned from synthetic CAD data can transfer effectively to substantially different engineering data, despite the substantial domain shift.
On SolidLetters, the transfer behaviour is more domain-dependent: synthetic pretraining provides a clear improvement, while engineering pretraining remains close to the baseline and hobbyist pretraining slightly decreases performance. This may be related to the highly homogeneous face-type distribution of SolidLetters, which differs substantially from the broader distributions of hobbyist and engineering data (see Figure \ref{fig:face_dist}). Overall, same-domain pretraining can be beneficial, but is not required for effective transfer.

\begin{figure}[htb]
  \centering
  \includegraphics[width=\columnwidth]{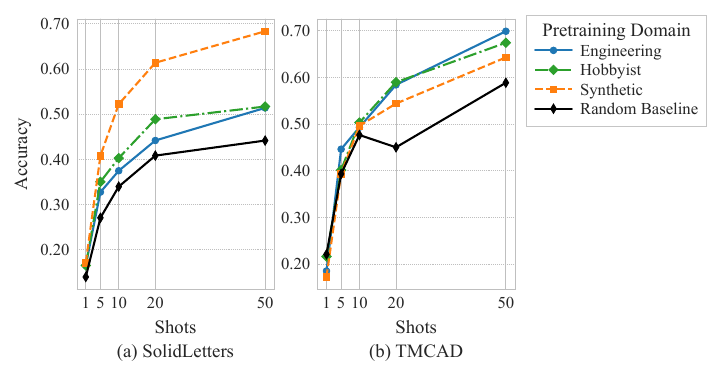}
\caption{Few-shot classification accuracy after contrastive pretraining on datasets from different CAD domains using Drop Nodes and Split Face.}
\label{fig:few_shot_cls_domain}
\end{figure}

The few-shot results in Figure~\ref{fig:few_shot_cls_domain} further demonstrate effective transfer to TMCAD. 
The differences between pretraining domains are small at low shot counts. As supervision increases, engineering pretraining performs strongest, while hobbyist and synthetic pretraining also remain clearly beneficial.
On SolidLetters, synthetic pretraining yields the greatest improvements, especially when more labelled samples are available, while engineering and hobbyist pretraining remain less effective. Therefore, same-domain pretraining offers advantages on both datasets, but representations learned from other CAD domains can still transfer effectively.

\begin{figure}[htb]
  \centering
  \includegraphics[width=\columnwidth]{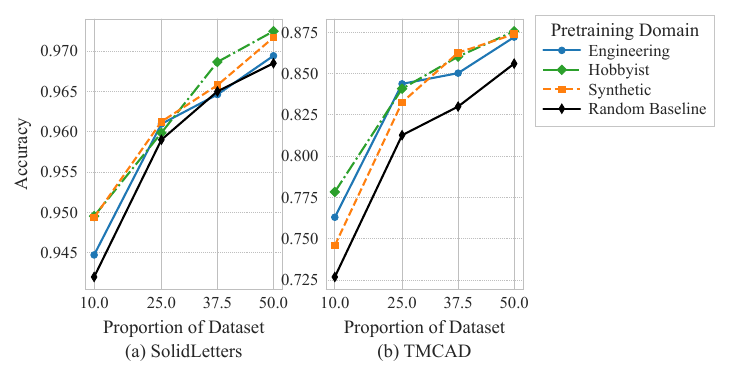}
    \caption{Classification accuracy after contrastive pretraining with Drop Nodes and Split Face on datasets from different CAD domains, followed by supervised fine-tuning on different fractions of the training data.}
  \label{fig:fine_tuning_cls_domain}
\end{figure}

On TMCAD, cross-domain pretraining benefits persist as increasing amounts of labelled data become available (see Figure~\ref{fig:fine_tuning_cls_domain}). All three pretraining domains outperform the baseline across the evaluated training fractions. No pretraining domain consistently performs strongest, and differences between them generally decrease with increasing supervision. 
On SolidLetters, all pretrained models outperform the random baseline.However, the baseline already exceeds 0.94 accuracy at 10\%, leaving little room for improvement and resulting in comparatively small differences between pretraining domains. This suggests that additional labelled target data can increasingly compensate for differences between the pretraining domains.

Overall, the classification results demonstrate effective cross-domain transfer, particularly on the engineering-oriented TMCAD dataset, where substantial benefits are already observed without supervised adaptation. In contrast, transfer to SolidLetters is more dependent on the pretraining domain. With increasing labelled target data, these differences become less pronounced.
\subsubsection{Segmentation}
\begin{figure}[htbp]
  \centering
  \includegraphics[width=\columnwidth]{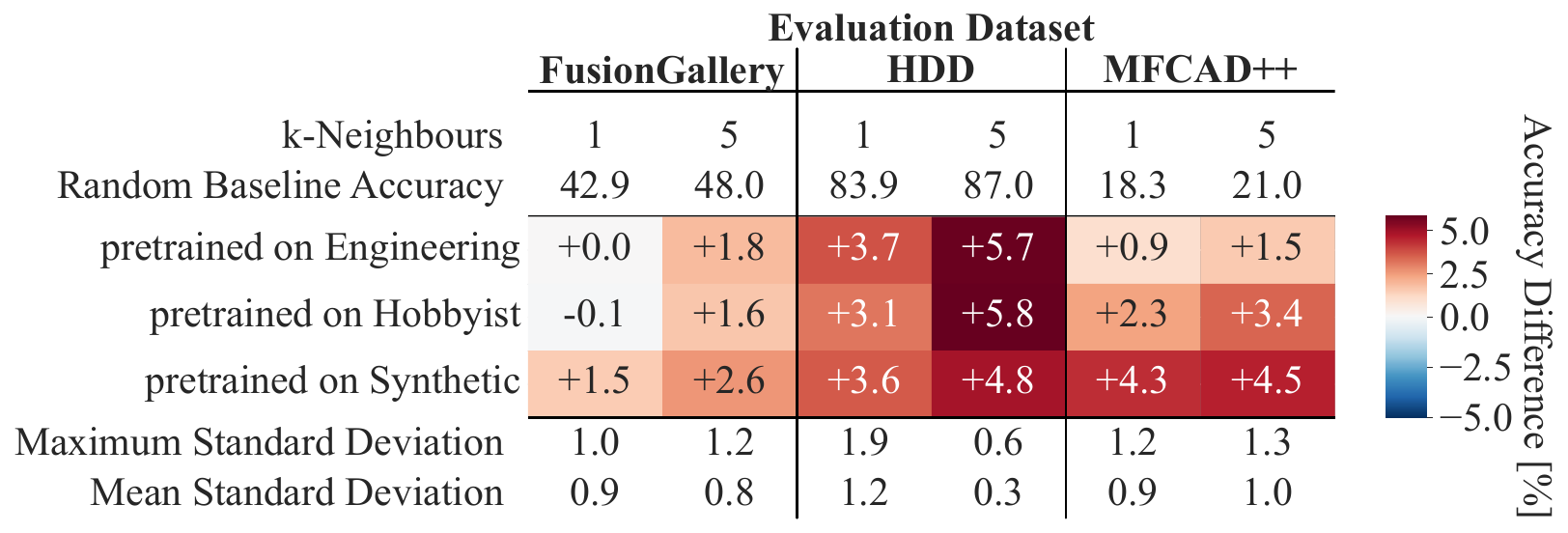}
  \caption{Difference in KNN accuracy from the randomly initialised baseline after contrastive pretraining on datasets from different CAD domains using Mirror Edge and Rotate.}
  \label{fig:knn_seg_domain}
\end{figure}

The KNN results further demonstrate effective cross-domain transfer to engineering-oriented CAD data (Figure~\ref{fig:knn_seg_domain}). On HDD, engineering and hobbyist pretraining provide similarly large gains, while synthetic pretraining performs slightly worse but remains substantially above the baseline. Notably, this shows that the effective transfer from synthetic to engineering data observed for classification also extends to node-level segmentation.
 On FusionGallery, engineering and hobbyist pretraining perform similarly, providing small improvements for $k=5$ but remaining close to the baseline for $k=1$. Pretraining on synthetic data provides the strongest improvement despite the domain shift, which may partly reflect the substantially larger amount of synthetic pretraining data. While MFCAD++ is dominated by planar faces, its scale also provides substantial absolute numbers of other face types for contrastive pretraining, potentially supporting more diverse representations. Evaluation on MFCAD++ shows a clearer advantage for same-domain synthetic pretraining, although hobbyist and engineering pretraining also remain beneficial. Overall, cross-domain transfer is effective for HDD and MFCAD++, while improvements on FusionGallery remain comparatively small, with domain similarity alone not determining transfer performance.

\begin{figure}[htb]
  \centering
  \includegraphics[width=\columnwidth]{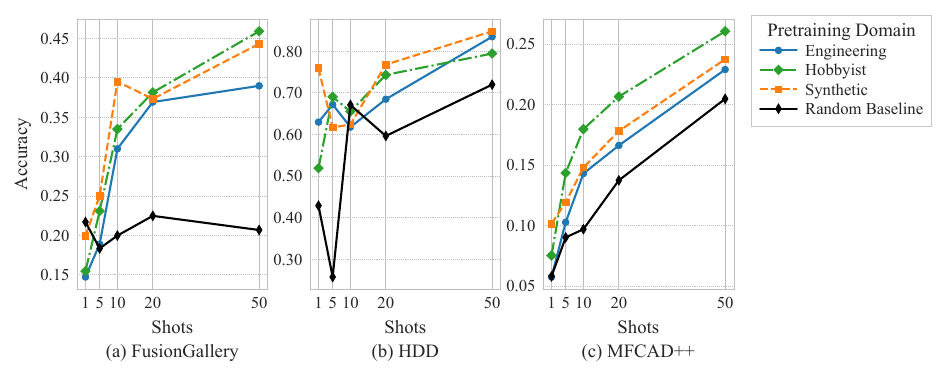}
\caption{Few-shot segmentation accuracy after contrastive pretraining on datasets from different CAD domains using Mirror Edge and Rotate.}
  \label{fig:fewshot_seg_domain}
\end{figure}

Few-shot segmentation shows effective transfer from all three pretraining domains once sufficient target supervision becomes available (Figure~\ref{fig:fewshot_seg_domain}).
On HDD, the results vary considerably at very low shot counts, consistent with the previously observed variability caused by the part-based sampling procedure. From 20 shots onwards, all three pretraining domains clearly outperform the baseline with comparatively small differences between them.
On FusionGallery, synthetic and hobbyist pretraining perform strongest, while engineering pretraining trails behind at higher shot counts. On MFCAD++, hobbyist pretraining performs strongest despite the domain shift, differing from the KNN results where synthetic pretraining provides the largest improvement. Together, these results suggest that limited supervised adaptation can reduce the importance of domain similarity, with the best pretraining domain depending on the target dataset rather than solely on whether source and target belong to the same CAD domain.

\begin{figure}[htb]
  \centering
  \includegraphics[width=\columnwidth]{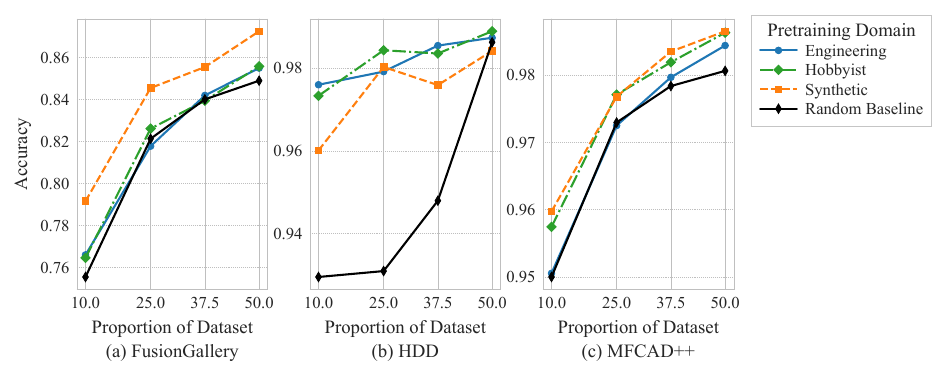}
    \caption{Segmentation accuracy after contrastive pretraining on datasets from different CAD domains using Mirror Edge and Rotate, followed by supervised fine-tuning on different fractions of the training data.}
  \label{fig:fine_tuning_seg_domain}
\end{figure}

Cross-domain pretraining remains beneficial during fine-tuning, particularly when less labelled target data are available (Figure~\ref{fig:fine_tuning_seg_domain}). On HDD, all three pretraining domains provide substantial improvements at lower training fractions, while differences between them are comparatively small. As more labelled data becomes available, the gap to the random baseline decreases considerably.
On FusionGallery, synthetic pretraining consistently performs strongest, which may partly be attributed to the larger amount of synthetic pretraining data discussed previously.  On MFCAD++, all three pretraining domains perform similarly and consistently improve upon the baseline, although the high overall accuracy leaves little room for substantial gains. Overall, these results further demonstrate that representations can transfer effectively across CAD domains and that the influence of the pretraining domain decreases as more labelled target data becomes available.

%The factors for good performance are: Amount of samples, sufficient overlap with the target domain. 

% parts per dataset, faces per dataset, number of classes.
\section{\uppercase{Conclusion}} 
We present a systematic investigation of augmentation-induced invariances for SimCLR-style contrastive learning on B-rep CAD models. The results show that augmentation effectiveness is strongly task dependent. Topology-altering augmentations produce the most transferable representations for graph-level classification, where combining complementary augmentations often yields additional gains. In contrast, node-level segmentation benefits primarily from geometric augmentations, while augmentation combinations provide smaller additional benefits. 
Across both tasks, contrastive pretraining substantially improves sample efficiency, frequently matching or exceeding the performance of randomly initialised models trained with considerably more labelled data. The largest and most persistent gains are observed on engineering-oriented datasets, highlighting the practical value of contrastive pretraining where labelled CAD data is limited. 
The domain-generalisation experiments demonstrate that scarcity of labelled engineering CAD data can be partially compensated by contrastive pretraining on data from other CAD domains. Both TMCAD and HDD benefit substantially from representations pretrained on synthetic and hobbyist data, showing that useful representations can cross domain boundaries even when source and target data differ considerably, thereby reducing data requirements for engineering tasks. Across the evaluated datasets, same-domain pretraining can provide an advantage, but is not consistently required for effective transfer. With increasing amounts of labelled target data, differences between pretraining domains generally decrease.

{
    \small
    \bibliographystyle{ieeenat_fullname}
    \bibliography{main}
}

\section*{\uppercase{Appendix}}

\section{\uppercase{Split Face Augmentation}} \label{app:split_face}
Split Face is a graph augmentation designed for UV-Net representations. The augmentation creates alternative graph decompositions of the same underlying geometry by randomly selecting face nodes with a probability of $p_{\text{split}} = 0.4$ and dividing their UV domains into two sub-faces. Let $G = (V, E)$ denote the face-adjacency graph, where each node $v_i \in V$ is associated with a UV-grid representation
\[ X_i \in \mathbb{R}^{H \times W \times C}, \] 
with $H$ and $W$ the UV-grid resolution and $C$ the number of feature channels. A selected face is divided along the horizontal dimension of its UV domain into two sub-faces
\[ X_i \rightarrow \left(X_i^{(L)}, X_i^{(R)}\right), \]
each of which is resampled back to the original resolution, i.e.\ $X_i^{(L)}, X_i^{(R)} \in \mathbb{R}^{H \times W \times C}$, ensuring compatibility with the network input representation. The two resulting sub-faces are represented by nodes $v_i^{(L)}$ and $v_i^{(R)}$, where $v_i^{(L)}$ replaces the original node $v_i$ and $v_i^{(R)}$ is added as a new node. An edge 
\[ e_{\text{split}} = \left(v_i^{(L)}, v_i^{(R)}\right) \]
is introduced between them to represent the newly created boundary. Existing edges incident to $v_i$ are then reassigned according to their geometric correspondence with the two sub-faces: edges associated entirely with a single sub-face are reassigned to the respective node, while edges spanning both sub-faces are split into two edges and resampled to the original edge resolution. The resulting graph
\[ G' = (V', E'), \qquad |V'| = |V| + N_{\text{split}}, \]
contains $N_{\text{split}}$ additional nodes, where $N_{\text{split}}$ denotes the number of selected face nodes. This preserves graph consistency while exposing the network to alternative decompositions of the same geometry.

\end{document}